\documentclass[letterpaper]{article} 
\usepackage{aaai2027}  
\usepackage[hyphens]{url}  
\usepackage{graphicx} 
\usepackage{natbib}  
\usepackage{caption} 
\usepackage{algorithm}
\usepackage{algorithmic}

\usepackage{newfloat}
\usepackage{listings}
\DeclareCaptionStyle{ruled}{labelfont=normalfont,labelsep=colon,strut=off} 
\floatstyle{ruled}
\newfloat{listing}{tb}{lst}{}
\floatname{listing}{Listing}

\usepackage{booktabs}

\usepackage[table]{xcolor}
\definecolor{g2tbg}{RGB}{232,237,250}
\definecolor{oursbg}{RGB}{238,235,248}
\definecolor{oursg2t}{RGB}{226,233,248}

\usepackage{amsmath}
\usepackage{amssymb}
\usepackage{bm}

\title{DynaPreserve: Temporally Aligned Dynamic Preservation for Text-Guided Multi-Human Motion Editing}
\author{
    Yebin Yang\textsuperscript{\rm 1},
    Di Wen\textsuperscript{\rm 1},
    Ruiping Liu\textsuperscript{\rm 1},
    Yufan Chen\textsuperscript{\rm 1},
    Junwei Zheng\textsuperscript{\rm 1},
    Chengzhi Wu\textsuperscript{\rm 1}, 
    Weitong Kong\textsuperscript{\rm 1},\\
    Wenhao Guo\textsuperscript{\rm 1},
    Kailun Yang\textsuperscript{\rm 2},
    Yuxia Wang\textsuperscript{\rm 3},
    Danda Pani Paudel\textsuperscript{\rm 3},
    Luc Van Gool\textsuperscript{\rm 3},
    Kunyu Peng\textsuperscript{\rm 4}\corresponding
}

\affiliations{
    \textsuperscript{\rm 1}Karlsruhe Institute of Technology\\
    \textsuperscript{\rm 2}Hunan University\\
    \textsuperscript{\rm 3}INSAIT, Sofia University ``St. Kliment Ohridski''\\
    \textsuperscript{\rm 4}The Chinese University of Hong Kong, Shenzhen\\
    \{yebin.yang, di.wen, ruiping.liu, yufan.chen,
    junwei.zheng, chengzhi.wu, weitong.kong, wenhao.guo,
    kunyu.peng\}@kit.edu\\
    kailun.yang@hnu.edu.cn,
    \{yuxia.wang, danda.paudel\}@insait.ai, vangool@vision.ee.ethz.ch
}

\begin{document}

\maketitle
\begin{abstract}
Text-guided multi-human motion editing must follow language instructions while preserving source content unrelated to the requested change. This is challenging because preservation varies across time, body parts, and interacting participants, while source and edited motions may be temporally misaligned. We introduce \textbf{DynaPreserve}, a DTW-guided framework that represents preservation as a continuous unit-level plan specifying what to preserve, how strongly, and from which source time. DTW supervision over trajectory, body-part, and interaction units trains a source-text predictor to estimate preservation strengths and temporal alignments. The predicted plan warps the source onto the output timeline and guides diffusion through a feature-level preservation field, noisy-space soft overwrite, and text-conditioned preserve guidance. We further introduce \textbf{DualEdit}, adding 10,410 fine-grained dyadic editing triplets to InterEdit3D for a total of 15,571 triplets. Experiments on both datasets demonstrate improved source preservation, target alignment, and motion quality. The dataset and code will be publicly released.
\end{abstract}

\begin{links}
    \link{Project}{https://github.com/YNG916/DynaPreserve}
\end{links}

\section{Introduction}

Text-guided human motion editing modifies an existing motion sequence through natural-language instructions rather than generating a new motion from scratch~\cite{athanasiou2024motionfix,li2025simmotionedit, hong2025salad,guo2025motionlab,wang2025unitmge, shi2026omnime,yang2026interedit}. 
Its central challenge is \emph{selective change}: the edited motion must follow the instruction while preserving source content unrelated to the requested modification. This is particularly difficult for multi-human motion, where participants are coupled through spatial relations, temporal coordination, and physical interactions~\cite{liang2024intergen,ruiz2024in2in,wang2024intercontrol, javedintermask,wang2025TIMotion,yang2026interedit}. Consequently, even a local edit, such as changing one person's gesture or adjusting the distance between two people, can affect poses, trajectories, contact timing, and inter-person relations.

Existing methods improve source-conditioned editing through diffusion, similarity-aware objectives, and invariance-oriented supervision~\cite{athanasiou2024motionfix,li2025simmotionedit,shi2026omnime,yang2026interedit}.
However, they largely treat preservation as a static or globally applied constraint. 
In multi-human editing, preservable content varies across time and across trajectory, body-part, and interaction units. Moreover, corresponding source content may shift in time when an instruction changes the speed, duration, or coordination of an interaction. Fixed masks or same-timestamp source constraints can therefore either suppress the intended edit or corrupt unaffected motion. A practical editor must determine \emph{what} to preserve, \emph{how strongly} to preserve it, and \emph{from which source time} it should be retrieved.

\begin{figure}[!t]
    \centering
    \includegraphics[width=\columnwidth]{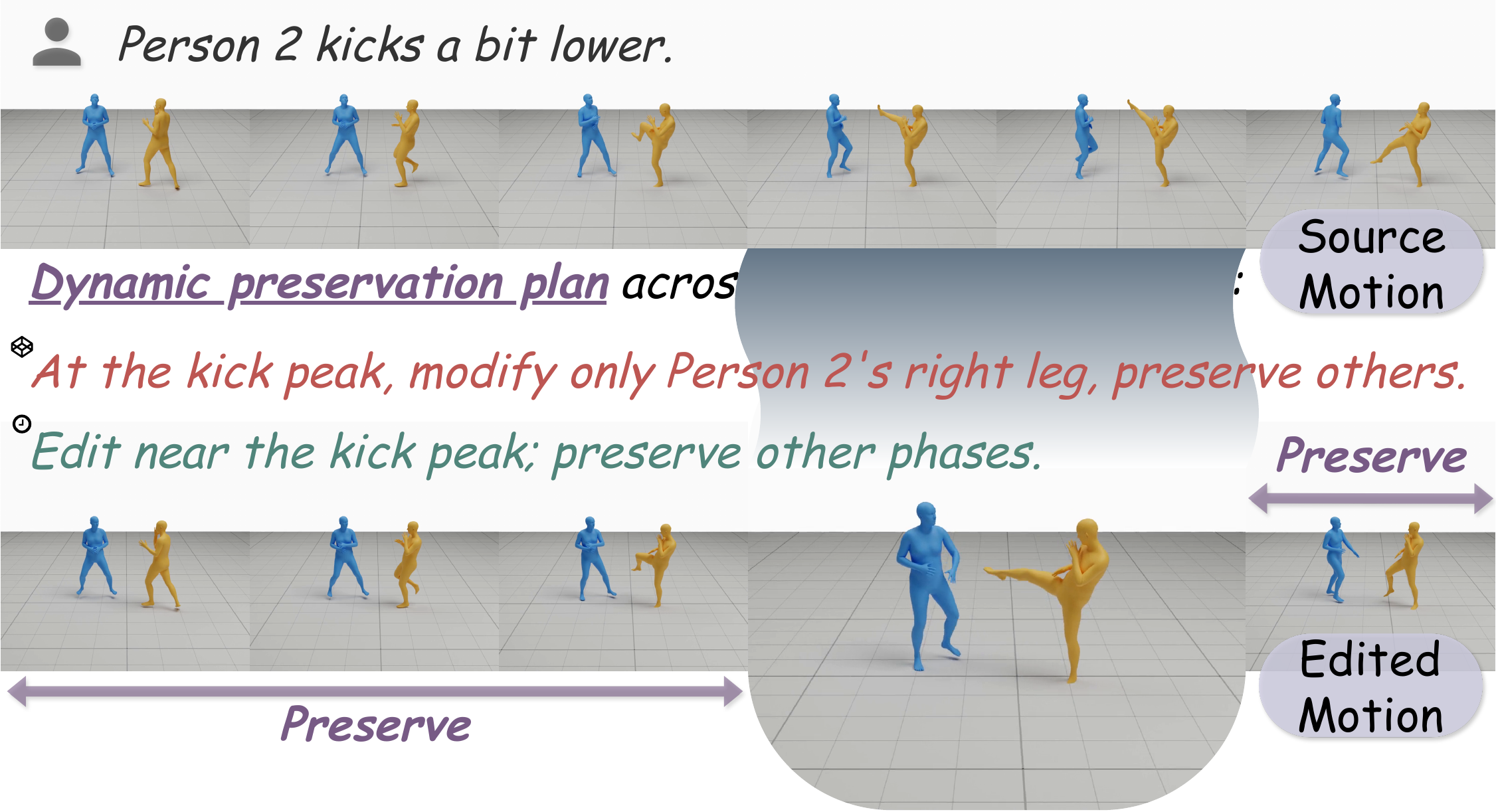}
    \caption{\textbf{Overview of DynaPreserve.}
    DynaPreserve predicts a dynamic preservation plan to temporally align the source and edit relevant components while preserving unaffected motion.
    }
    \label{fig:teaser}
\end{figure}

To address this challenge, we propose \textbf{DynaPreserve}, a DTW-guided dynamic preservation framework for text-guided multi-human motion editing. 
As illustrated in Fig.~\ref{fig:teaser}, DynaPreserve represents source preservation as a continuous unit-level plan over time. We decompose multi-human motions into trajectory, body-part, and interaction units and construct offline Dynamic Time Warping (DTW)~\cite{sakoe1978dynamic} supervision that provides two complementary signals: a preservation strength specifying how much each unit should be retained and a temporal alignment specifying where its corresponding content occurs in the source motion. A source-text-conditioned predictor estimates both fields without accessing the target motion at inference. 
The predicted alignment warps the source motion onto the output timeline, while the predicted strengths form a continuous feature-level preservation field. 
We incorporate this plan into diffusion editing through noisy-space soft overwrite and preservation-field conditioning, together with text-conditioned preserve guidance that isolates the additional preservation effect under the same text condition. This design improves source consistency without indiscriminately copying the source or overriding the edit instruction.

The existing InterEdit3D benchmark~\cite{yang2026interedit} provides limited supervision for fine-grained preservation because its candidate pairs are primarily retrieved according to single-person similarity, favoring action-level changes and large spatial variations over complete dyadic correspondence. We therefore collect $10,410$ new source--target--instruction triplets by retrieving candidate pairs in a complete dyadic motion space using a pretrained two-person motion-text retrieval model~\cite{liang2024intergen}. 
Combined with the $5,161$ InterEdit3D triplets, they form \textbf{DualEdit}, a benchmark of $15,571$ triplets with stronger dyadic correspondence and broader coverage of localized body, trajectory, timing, and interaction edits. Experiments on DualEdit and InterEdit3D show that DynaPreserve substantially improves source preservation while simultaneously improving target alignment and motion quality. 
In particular, it increases generated-to-source R@1 by $+87.1\%$ relative to InterEdit on DualEdit, without sacrificing instruction following.

Our contributions are summarized as follows:
\begin{itemize}
    \item We formulate source preservation in multi-human motion editing as a continuous, time-varying unit-level plan that jointly specifies preservation strength and source-time alignment.
    
    \item We propose DynaPreserve, which learns this plan from DTW-guided supervision and integrates it into diffusion editing through alignment-aware source warping, noisy-space soft overwrite, and text-conditioned preserve guidance.
    
    \item We introduce DualEdit, which augments InterEdit3D with $10,410$ new dyadic-similarity-based triplets to form a $15,571$-triplet benchmark, and demonstrate consistent improvements in source preservation, target alignment, and motion quality on both datasets.
\end{itemize}

\section{Related Work}

\noindent\textbf{Text-Driven Human Motion Generation.}
Text-driven motion generation has advanced through diffusion models~\cite{tevet2023mdm,zhang2022motiondiffuse,ren2023diffusion}, latent-space generation~\cite{kong2023priority,chen2023mld}, and retrieval augmentation~\cite{zhang2023remodiffuse}. While early studies primarily focus on single-person motions~\cite{Guo_2022_CVPR,petrovich2022temos,lee2024t2lm,li2025unimotion}, many real-world activities involve multiple interacting people~\cite{peng2024referring,peng2025hopadiff}. Accordingly, recent multi-human models capture spatial relations, temporal coordination, and participant-specific behaviors~\cite{liang2024intergen,ruiz2024in2in,wang2024intercontrol,javedintermask,wang2025TIMotion,wang2025intermoeindividualspecific3dhuman,liu2026hinthierarchicalinteractionmodeling}. However, these methods synthesize interactions from text rather than selectively modifying an existing source motion.

\noindent\textbf{Text-Guided Motion Editing and Preservation.}
Classical motion editing applies spatial, temporal, or kinematic constraints~\cite{lee1999hierarchical,gleicher2001motion,gleicher1997motion}, whereas recent learning-based methods formulate editing as source-conditioned text-guided motion generation~\cite{athanasiou2024motionfix,guo2025motionlab,hong2025salad,zhang2025kinmo,wang2025unitmge}. MotionFix~\cite{athanasiou2024motionfix} establishes a single-person editing benchmark; SimMotionEdit~\cite{li2025simmotionedit} introduces source--target similarity learning; OmniME~\cite{shi2026omnime} balances intended changes and invariance; and FrankenMotion~\cite{li2026frankenmotion} studies part-level control and composition. InterEdit~\cite{yang2026interedit} further extends text-guided editing to two-person interactions. Nevertheless, existing approaches do not explicitly model source preservation as a time-varying and temporally aligned process across trajectories, body parts, and inter-person relations. This becomes critical when an edit changes interaction timing, duration, roles, or spatial configuration, causing preserved content to shift along the source timeline. DynaPreserve addresses this limitation by jointly predicting continuous unit-level preservation strengths and source-time correspondences.

\section{Dataset}
\label{sec:dataset}
We introduce \textbf{DualEdit-New}, a collection of source--target--instruction triplets derived from the InterHuman motion corpus~\cite{liang2024intergen}. Using a pretrained two-person motion--text retrieval model, we retrieve motion pairs by similarity in a joint dyadic representation space. This produces pairs that share the same overall interaction structure while differing meaningfully in local poses, body movements, trajectories, timing, or inter-person relations. Each pair is annotated with a natural-language editing instruction, and invalid, ambiguous, or near-duplicate pairs are removed.

\begin{figure}[t]
    \centering
    \includegraphics[width=\columnwidth]
    {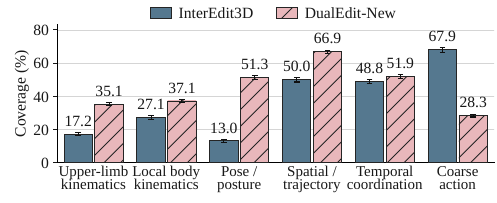}
    \caption{
    Multi-label edit-type coverage of InterEdit3D and DualEdit-New. DualEdit-New denotes only the 10,410 newly collected triplets. Each instruction may contain multiple edit types. Error bars indicate 95\% Wilson confidence intervals.
    }
    \label{fig:dataset_edit_coverage}
\end{figure}

In contrast, InterEdit3D~\cite{yang2026interedit}, the first benchmark for text-guided multi-human motion editing, constructs source--target pairs primarily through single-person motion retrieval. 
While this strategy yields diverse edits, it tends to favor action-level changes and large spatial variations over fine-grained correspondence across the full two-person interaction. 
Consequently, its instructions are dominated by coarse action edits, with relatively few localized kinematic or postural modifications (Fig.~\ref{fig:dataset_edit_coverage}), limiting its suitability for source-preserving editing. 
DualEdit-New shifts the instruction distribution from coarse action replacement toward localized kinematic, postural, and spatial edits (Fig.~\ref{fig:dataset_edit_coverage}). 

After filtering, DualEdit-New contains $10,410$ triplets. 
We combine these with the $5,161$ original InterEdit3D samples to form \textbf{DualEdit}, comprising $15,571$ triplets.
We retain the original InterEdit3D splits and partition the new samples to maintain an approximately 80/10/10 train/validation/test ratio. As shown in Table~\ref{tab:dataset_comparison}, the resulting dataset exhibits higher dyadic source--target similarity and higher preservation potential, providing stronger supervision for editing localized content while retaining the surrounding interaction. By improving scale, edit granularity, and dyadic correspondence, DualEdit provides a more suitable benchmark for fine-grained, preservation-aware multi-human motion editing. 
The dataset is annotated by $8$ annotators, with cross-checking conducted to ensure annotation quality. Samples with high inter-annotator disagreement are discarded.
Further construction and quality-control details are provided in the supplementary material.

\begin{table}[t]
\centering
\resizebox{\linewidth}{!}{%
\begin{tabular}{lcccc}
\toprule
Dataset
& \# Triplets
& Dyadic Sim. $\uparrow$
& \shortstack{TN Dyadic\\Distance $\downarrow$}
& \shortstack{Preservation\\Potential (\%) $\uparrow$} \\
\midrule
InterEdit3D
& 5,161
& 0.8613
& 1.0260
& 28.47 \\
DualEdit
& 15,571
& 0.9228
& 0.9657
& 35.37 \\
\bottomrule
\end{tabular}%
}
\caption{
Comparison of InterEdit3D and DualEdit datasets. 
Dyadic similarity uses the frozen motion encoder, while temporally normalized (TN) dyadic distance provides an embedding-independent comparison directly based on standardized motion features. Preservation potential is the sample-averaged percentage of valid unit-time positions with $\alpha^{\mathrm{gt}}_{j,p}\geq0.5$.
}
\label{tab:dataset_comparison}
\end{table}

\section{Method}
\label{sec:method}

\subsection{Overview}
\label{sec:method_overview}
Given a two-person source motion $\mathbf{S}\in\mathbb{R}^{T_s\times 2D}$ and an edit instruction $c$, our goal is to generate an edited motion $\widehat{\mathbf{X}}_0\in\mathbb{R}^{T_x\times 2D}$ that follows the instruction while preserving source content unrelated to the edit. Here, $T_s$ is the source length, $T_x$ is the target length during training or desired output length during inference, and $D$ is the motion feature dimension of each person, comprising global joint positions and velocities, local 6D rotations, and foot contacts.

Because preservable content varies across participants, body parts, and time, and may be temporally misaligned between source and edited motions, we represent preservation using two continuous unit-level fields:
\begin{equation}
\boldsymbol{\alpha}
\in [0,1]^{T_x\times P},
\qquad
\mathbf{u}
\in [0,1]^{T_x\times P},
\label{eq:preserve_fields}
\end{equation}
where $P$ is the number of motion units. For output frame $j$ and unit $p$, $\alpha_{j,p}$ specifies the preservation strength, while $u_{j,p}$ specifies the normalized source time from which the corresponding content is retrieved.

\begin{figure*}[!t]
    \centering
    \includegraphics[width=\textwidth]{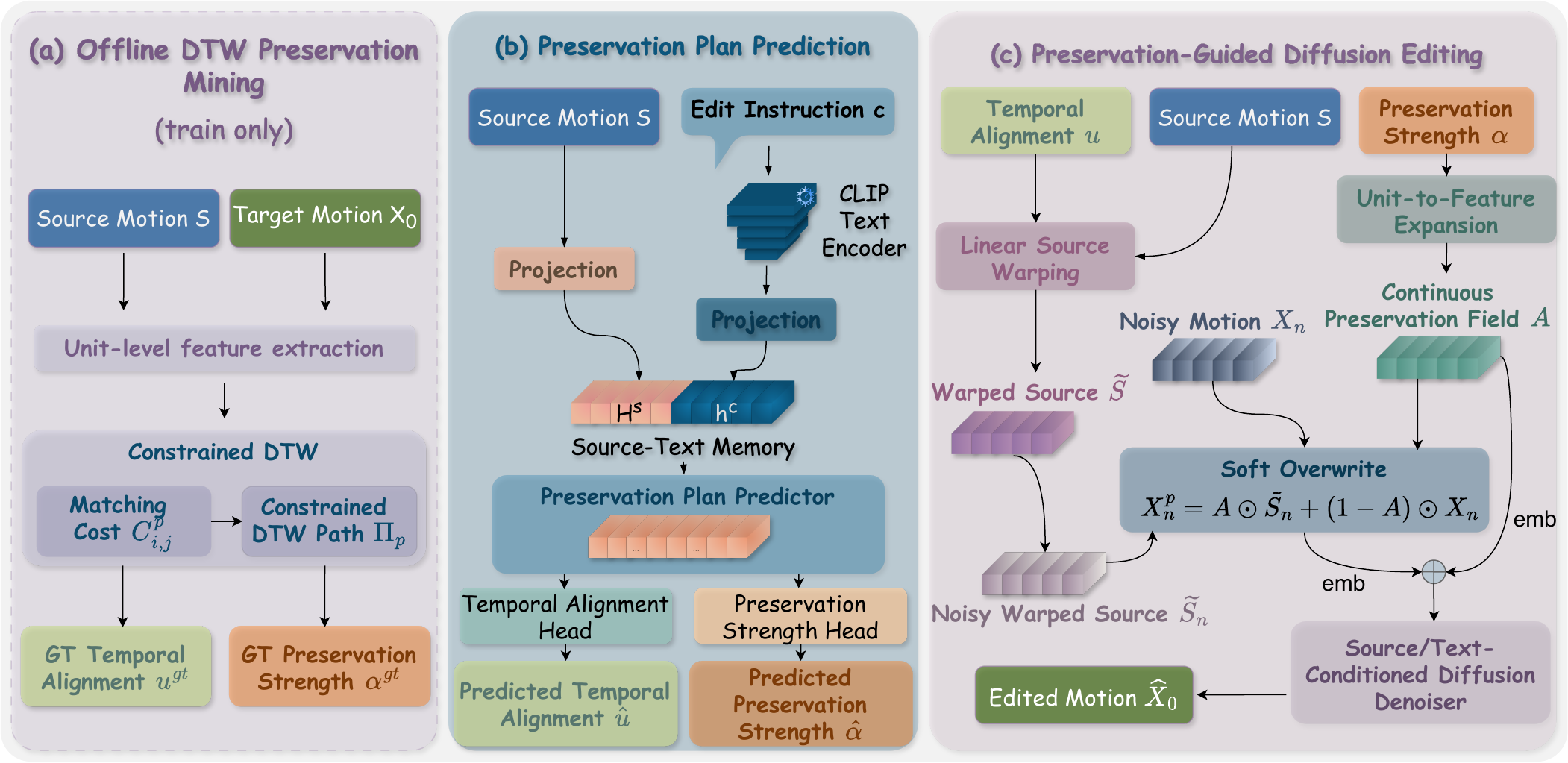}
    \caption{
    \textbf{Framework of DynaPreserve.}
    (a) Offline unit-level DTW mines temporal-alignment and preservation-strength supervision.
    (b) A source-text-conditioned preservation-plan predictor estimates the preservation plan without the target motion.
    (c) The predicted plan guides preservation-aware diffusion editing through source warping, noisy-space soft overwrite, and preservation-field conditioning.
    }
    \label{fig:framework}
\end{figure*}

As illustrated in Fig.~\ref{fig:framework}, DynaPreserve has three stages. First, unit-level Dynamic Time Warping (DTW)~\cite{sakoe1978dynamic} constructs offline preservation-strength and temporal-alignment supervision from paired source and target motions. Second, a source-text-conditioned predictor estimates $\widehat{\boldsymbol{\alpha}}$ and $\widehat{\mathbf{u}}$ from the source motion, instruction, and desired output length. Third, $\widehat{\mathbf{u}}$ warps the source onto the output timeline, while $\widehat{\boldsymbol{\alpha}}$ is expanded into a feature-level preservation field that guides diffusion through noisy-space soft overwrite, preservation-field conditioning, and text-conditioned preserve guidance.

\subsection{Unit-Level DTW Preservation Supervision}
\label{sec:dtw_supervision}

\noindent\textbf{Motion-unit decomposition.}
We decompose each two-person motion into $14$ semantic units: one trajectory and five body-part units per participant, plus root- and hand-level interaction units. Trajectory features encode root displacement, velocity, and facing direction, while body-part features include local rotations, positions, velocities, and leg foot contacts. Interaction units capture relative root configurations and inter-person hand distances.

\noindent\textbf{Unit-level temporal alignment.}
For each unit $p$, we jointly standardize the source and target feature sequences and compute a constrained DTW path using dimension-normalized squared Euclidean costs. Let $C^{p}_{i,j}$ denote the matching cost between source frame $i$ and target frame $j$ for unit $p$, where $i\in\{1,\ldots,T_s\}$ and $j\in\{1,\ldots,T_x\}$. For each target frame $j$, let $\mathcal{I}^{p}_{j}$ contain all source-frame indices aligned with it by the DTW path. These aligned frames are aggregated as
\begin{equation}
\begin{aligned}
w^{p}_{i,j}
&=
\frac{
\exp\!\left(-C^{p}_{i,j}/\tau_{\mathrm a}\right)
}{
\sum_{k\in\mathcal{I}^{p}_{j}}
\exp\!\left(-C^{p}_{k,j}/\tau_{\mathrm a}\right)
},
\qquad i\in\mathcal{I}^{p}_{j},
\\
u^{\mathrm{gt}}_{j,p}
&=
\frac{1}{T_s-1}
\sum_{i\in\mathcal{I}^{p}_{j}}
w^{p}_{i,j}(i-1),
\end{aligned}
\label{eq:gt_alignment}
\end{equation}
where $\tau_{\mathrm a}$ is the alignment temperature, $w^{p}_{i,j}$ is the normalized matching weight, and $u^{\mathrm{gt}}_{j,p}\in[0,1]$ is the ground-truth source coordinate for unit $p$ at frame $j$.
Standard DTW may align one target frame with multiple neighboring source frames, while selecting a single frame arbitrarily may introduce temporal discontinuities. We therefore compute a cost-weighted average of their temporal indices. Since the constrained monotonic DTW path keeps these candidates local, the resulting coordinate represents a continuous local correspondence rather than a mixture of unrelated motion moments. We use the same weights to compute the aligned matching cost
\(
d_{j,p}
=
\sum_{i\in\mathcal{I}^{p}_{j}}
w^{p}_{i,j}C^{p}_{i,j},
\)
which summarizes the local source--target discrepancy after temporal alignment.

\noindent\textbf{Continuous preservation strength.}
A small aligned matching cost $d_{j,p}$ indicates that the corresponding source and target units are similar and can therefore be preserved more strongly. Since cost scales differ across units, we compute unit-wise thresholds at shared lower and upper quantile levels, and use them to normalize the aligned costs into continuous preservation strengths:
\begin{equation}
\begin{aligned}
z_{j,p}
&=
\operatorname{clip}
\left(
\frac{
d_{j,p}-q^{\mathrm{low}}_p
}{
q^{\mathrm{high}}_p-q^{\mathrm{low}}_p+\varepsilon
},
0,1
\right),
\\
\alpha^{\mathrm{gt}}_{j,p}
&=
V_{j,p}
\left[
1-z_{j,p}^{2}
\left(3-2z_{j,p}\right)
\right].
\end{aligned}
\label{eq:gt_alpha}
\end{equation}
Here, $q^{\mathrm{low}}_p$ and $q^{\mathrm{high}}_p$ are the cost thresholds obtained at the shared lower and upper quantile levels for unit $p$, $V_{j,p}\in\{0,1\}$ indicates a valid correspondence, and $\varepsilon$ ensures numerical stability. This smooth mapping assigns high preservation strengths to well-matched regions and low strengths to dissimilar regions.

\subsection{Source-Text Preservation Plan Predictor}
\label{sec:preserve_predictor}
The target motion used to construct $(\boldsymbol{\alpha}^{\mathrm{gt}},\mathbf{u}^{\mathrm{gt}})$ is unavailable during inference. We therefore train a preservation-plan predictor
\begin{equation}
f_{\phi}
\left(
\mathbf{S},c,T_x
\right)
=
\left(
\widehat{\boldsymbol{\alpha}},
\widehat{\mathbf{u}}
\right)
\label{eq:predictor_definition}
\end{equation}
to infer the dynamic preservation plan from the source motion, edit instruction, and desired output length.

\noindent\textbf{Source-text memory.}
The predictor is implemented as a lightweight Transformer decoder. Let $\mathbf{S}^{\mathrm{norm}}$ denote the normalized source motion, which is projected into a sequence of source tokens:
\begin{equation}
\mathbf{H}^{s}
=
\operatorname{PE}
\left(
\mathbf{S}^{\mathrm{norm}}\mathbf{W}_{s}
+
\mathbf{b}_{s}
\right),
\label{eq:source_tokens}
\end{equation}
where $\operatorname{PE}(\cdot)$ denotes positional encoding. The instruction embedding $\mathbf{e}_{c}$ is projected into a text token:
\begin{equation}
\mathbf{h}^{c}
=
\mathbf{e}_{c}\mathbf{W}_{c}
+
\mathbf{b}_{c}.
\label{eq:text_token}
\end{equation}
The text token and valid source tokens are concatenated to form the decoder memory:
\begin{equation}
\mathbf{M}
=
\left[
\mathbf{h}^{c};
\mathbf{H}^{s}
\right].
\label{eq:predictor_memory}
\end{equation}
A learned query token is repeated over the $T_x$ output positions and augmented with positional encodings:
\begin{equation}
\mathbf{Q}
=
\operatorname{PE}
\left(
\left[
\mathbf{q},
\ldots,
\mathbf{q}
\right]
\right)
\in\mathbb{R}^{T_x\times d_h}.
\label{eq:target_queries}
\end{equation}
The output-time representations are obtained by attending to the source-text memory:
\begin{equation}
\mathbf{H}
=
\operatorname{TransformerDecoder}
\left(
\mathbf{Q},\mathbf{M}
\right),
\label{eq:predictor_decoder}
\end{equation}
where $\mathbf{H}\in\mathbb{R}^{T_x\times d_h}$ and $d_h$ is the hidden dimension.

\noindent\textbf{Preservation-strength prediction.}
A linear prediction head followed by a sigmoid produces one preservation strength for every output frame and motion unit:
\begin{equation}
\widehat{\boldsymbol{\alpha}}
=
\sigma
\left(
\mathbf{H}\mathbf{W}_{\alpha}
+
\mathbf{b}_{\alpha}
\right).
\label{eq:alpha_prediction}
\end{equation}
Invalid output positions are subsequently set to zero.

\noindent\textbf{Monotonic temporal-coordinate prediction.}
Independently regressing every temporal coordinate may produce non-monotonic source alignments. We instead predict positive increments:
\begin{equation}
\delta_{j,p}
=
m_j
\left[
\operatorname{softplus}
\left(
\left[
\mathbf{H}\mathbf{W}_{u}
+
\mathbf{b}_{u}
\right]_{j,p}
\right)
+
\varepsilon
\right],
\label{eq:positive_increment}
\end{equation}
where $m_j\in\{0,1\}$ indicates whether output position $j$ is valid.
The predicted temporal coordinate is obtained by normalizing the cumulative increments:
\begin{equation}
\widehat{u}_{j,p}
=
m_j
\operatorname{clip}
\left(
\frac{
\displaystyle
\sum_{k=1}^{j}\delta_{k,p}
-
\frac{1}{2}\delta_{j,p}
}{
\displaystyle
\sum_{k=1}^{T_x}\delta_{k,p}
+
\varepsilon
},
0,1
\right).
\label{eq:monotonic_u}
\end{equation}
Since all valid increments are positive, the resulting temporal coordinates are monotonic over valid output positions. The midpoint correction $-\frac{1}{2}\delta_{j,p}$ places each coordinate near the center of its predicted temporal interval rather than at the interval boundary.

\subsection{Alignment-Aware Feature-Level Preservation}
\label{sec:feature_preservation}
Given a preservation plan $(\boldsymbol{\alpha},\mathbf{u})$, we construct a source reference aligned with the output timeline and a continuous feature-level preservation field. During training, we initially use $(\boldsymbol{\alpha}^{\mathrm{gt}}, \mathbf{u}^{\mathrm{gt}})$ and gradually mix in $(\widehat{\boldsymbol{\alpha}},\widehat{\mathbf{u}})$; during inference, we use only $(\widehat{\boldsymbol{\alpha}},\widehat{\mathbf{u}})$.

\noindent\textbf{Source warping and feature-level expansion.}
For each trajectory or body-part unit $p$, let $\mathcal{G}_{p,g}$ denote a predefined group of associated motion channels and let $\lambda_{p,g}$ be its application weight. The normalized coordinate $u_{j,p}$ is first converted into the continuous source-frame position
\(
r_{j,p}=1+u_{j,p}(T_s-1).
\)
Let
\(
i^-_{j,p}=\lfloor r_{j,p}\rfloor
\),
\(
i^+_{j,p}=\min(i^-_{j,p}+1,T_s)
\), and
\(
\eta_{j,p}=r_{j,p}-i^-_{j,p}
\).
The aligned source channels are obtained by linear interpolation:
\begin{equation}
\widetilde{\mathbf{S}}_{j,\mathcal{G}_{p,g}}
=
(1-\eta_{j,p})
\mathbf{S}_{i^-_{j,p},\mathcal{G}_{p,g}}
+
\eta_{j,p}
\mathbf{S}_{i^+_{j,p},\mathcal{G}_{p,g}}.
\label{eq:source_warp}
\end{equation}
The corresponding unit-level strength is then expanded to its associated motion channels:
\begin{equation}
A_{j,k}
=
m_j
\operatorname{clip}
\left(
\max_{\substack{(p,g):\\k\in\mathcal{G}_{p,g}}}
\lambda_{p,g}\alpha_{j,p},
0,1
\right).
\label{eq:feature_alpha}
\end{equation}
The maximum resolves channels influenced by multiple feature groups. 
The resulting field $\mathbf{A}\in[0,1]^{T_x\times 2D}$ specifies the preservation strength for every output frame and motion channel.
The root- and hand-level interaction units remain part of the DTW supervision and jointly train the shared preservation-plan predictor. However, interaction features are relations induced by multiple motion channels rather than independent channels in the motion representation. 
Directly converting them into overwrite values could impose redundant or inconsistent constraints and hinder instructions that modify the interaction. 
We therefore use interaction units to supervise preservation planning, while applying feature-level preservation only to trajectory and body-part channels.

\subsection{Preservation-Guided Diffusion Editing}
\label{sec:preserve_diffusion}
Following the InterEdit~\cite{yang2026interedit} backbone, our denoiser adopts the $x_0$-prediction parameterization and predicts the clean edited motion from the noisy state $\mathbf{X}_n$~\cite{tevet2023mdm}.

\noindent\textbf{Noisy-space soft overwrite.}
Directly inserting clean source values into a noisy diffusion state would mix incompatible noise levels. We therefore diffuse the warped source reference to the current timestep:
\begin{equation}
\widetilde{\mathbf{S}}_{n}
=
\sqrt{\bar{\gamma}_{n}}
\widetilde{\mathbf{S}}
+
\sqrt{1-\bar{\gamma}_{n}}
\boldsymbol{\epsilon}_{s},
\qquad
\boldsymbol{\epsilon}_{s}
\sim
\mathcal{N}(\mathbf{0},\mathbf{I}),
\label{eq:noised_source_reference}
\end{equation}
where $\bar{\gamma}_{n}$ denotes the cumulative diffusion coefficient. We then construct the preservation-conditioned noisy state
\begin{equation}
\mathbf{X}^{p}_{n}
=
\mathbf{A}\odot\widetilde{\mathbf{S}}_{n}
+
(\mathbf{1}-\mathbf{A})\odot\mathbf{X}_{n},
\label{eq:soft_overwrite}
\end{equation}
where $\odot$ denotes element-wise multiplication. Thus, channels with high preservation strength follow the temporally aligned source, whereas channels with low strength remain free to be edited.

The overwrite is applied only to the preservation branch. The field $\mathbf{A}$ is additionally projected as preservation-field conditioning, while $\widetilde{\mathbf{S}}$ enters the network only through the noised motion state in Eq.~\eqref{eq:soft_overwrite}. This avoids repeatedly exposing the denoiser to a clean source value that could encourage direct source copying.

\noindent\textbf{Text-conditioned preserve guidance.}
We construct three denoising branches. All retain the source-motion embedding because the task is source-conditioned editing:
a source-only branch $\widehat{\mathbf{X}}^{s}_{0}$, a source-text branch $\widehat{\mathbf{X}}^{c}_{0}$, and a source-text-preserve branch $\widehat{\mathbf{X}}^{c,p}_{0}$. The last branch additionally receives
$\mathbf{X}^{p}_{n}$ and $\mathbf{A}$. Their clean-motion predictions are combined as
\begin{equation}
\begin{aligned}
\widehat{\mathbf{X}}_{0}
={}&
\widehat{\mathbf{X}}^{s}_{0}
+
s_{c}
\left(
\widehat{\mathbf{X}}^{c}_{0}
-
\widehat{\mathbf{X}}^{s}_{0}
\right)
\\
&+
s_{\mathrm{pres}}
\left(
\widehat{\mathbf{X}}^{c,p}_{0}
-
\widehat{\mathbf{X}}^{c}_{0}
\right),
\end{aligned}
\label{eq:preserve_cfg}
\end{equation}
where $s_c$ and $s_{\mathrm{pres}}$ are the text- and preservation-guidance scales.
The first residual introduces the instruction-conditioned edit direction, while the second isolates the additional preservation effect under the same text condition, rather than replacing the text direction or pulling the entire prediction indiscriminately toward the source.

\subsection{Training Objectives}
\label{sec:training_objectives}
\noindent\textbf{Preservation-plan supervision.}
The preservation-plan predictor is supervised by the offline DTW fields. Let $V_{j,p}\in\{0,1\}$ indicate whether unit $p$ is valid at output frame $j$, and let $\operatorname{SL1}$ denote the smooth $L_1$ loss. The preservation-strength loss is
\begin{equation}
\mathcal{L}_{\alpha}
=
\frac{
\displaystyle
\sum_{j,p}
\operatorname{SL1}
\left(
V_{j,p}\widehat{\alpha}_{j,p},
V_{j,p}\alpha^{\mathrm{gt}}_{j,p}
\right)
}{
\displaystyle
\sum_{j,p}V_{j,p}
+
\varepsilon
}.
\label{eq:alpha_loss}
\end{equation}
The preservation-strength loss specifies how strongly source content should be retained, but not which source time should be retrieved. We therefore directly supervise the predicted temporal coordinates. Since the coordinate $u_{j,p}$ has little influence when the corresponding source content is weakly preserved, we set
\(
W^{u}_{j,p}=V_{j,p}\alpha^{\mathrm{gt}}_{j,p}
\)
and optimize
\begin{equation}
\mathcal{L}_{u}
=
\frac{
\displaystyle
\sum_{j,p}
\operatorname{SL1}
\left(
W^{u}_{j,p}\widehat{u}_{j,p},
W^{u}_{j,p}u^{\mathrm{gt}}_{j,p}
\right)
}{
\displaystyle
\sum_{j,p}W^{u}_{j,p}
+
\varepsilon
}.
\label{eq:temporal_loss}
\end{equation}
We additionally regularize the variation of the predicted
source coordinates using a validity-masked regularizer $\mathcal{L}_{\mathrm{sm}}$. All $P$ units contribute to the preservation-plan losses.

\noindent\textbf{Feature-level preservation and editing.}
With $g_n=\mathbf{1}[n\leq\bar n]$ as the low-noise gate, we define
\begin{equation}
\mathbf{W}^{\mathrm{pres}}
=
g_n\mathbf{V}^{\mathrm{feat}}\odot\mathbf{A},
\qquad
\mathbf{W}^{\mathrm{edit}}
=
g_n\mathbf{V}^{\mathrm{feat}}\odot(\mathbf{1}-\mathbf{A}),
\label{eq:preserve_edit_weights}
\end{equation}
where $\mathbf{V}^{\mathrm{feat}}$ is the valid motion mask. Using normalized weighted smooth $L_1$ losses, $\mathcal{L}_{\mathrm{pres}}$ matches the clean prediction to $\widetilde{\mathbf{S}}$ under $\mathbf{W}^{\mathrm{pres}}$, while $\mathcal{L}_{\mathrm{edit}}$ reinforces the target supervision in low-preservation regions under $\mathbf{W}^{\mathrm{edit}}$. The warped source is therefore a preservation reference rather than a replacement for the diffusion target $\mathbf{X}_0$.

\noindent\textbf{Overall objective.}
Let $\mathcal{L}_{\mathrm{base}}$ denote the original InterEdit training objective~\cite{yang2026interedit}, including its diffusion and auxiliary losses. Our final objective is
\begin{equation}
\begin{aligned}
\mathcal{L}
={}&
\mathcal{L}_{\mathrm{base}}
+
\lambda_{\alpha}\mathcal{L}_{\alpha}
+
\lambda_{u}\mathcal{L}_{u}
+
\lambda_{\mathrm{sm}}\mathcal{L}_{\mathrm{sm}}
\\
&+
\lambda_{\mathrm{pres}}\mathcal{L}_{\mathrm{pres}}
+
\lambda_{\mathrm{edit}}\mathcal{L}_{\mathrm{edit}}.
\end{aligned}
\label{eq:total_objective}
\end{equation}

\noindent\textbf{Training and inference.}
During training, the ground-truth DTW fields supervise the predictor throughout. For diffusion conditioning, they are initially used to construct $\widetilde{\mathbf{S}}$ and $\mathbf{A}$, after which predicted fields are gradually introduced through a GT-to-prediction mixing schedule to reduce the training--inference discrepancy. During inference, only the predicted $(\widehat{\boldsymbol{\alpha}},\widehat{\mathbf{u}})$ are used. The final motion is generated with DDIM sampling and the guidance in Eq.~\eqref{eq:preserve_cfg}.

\begin{table*}[t]
\centering
\small
\setlength{\tabcolsep}{5pt}
\renewcommand{\arraystretch}{1.10}
\begin{tabular}{@{}l c ccc ccc@{}}
\toprule
& & \multicolumn{3}{c}{generated-to-source retrieval (\%) $\uparrow$} 
& \multicolumn{3}{c}{generated-to-target retrieval (\%) $\uparrow$} \\
\cmidrule(lr){3-5} \cmidrule(lr){6-8}
Method & FID $\downarrow$ 
& R@1 & R@2 & R@3 
& R@1 & R@2 & R@3 \\
\midrule

\multicolumn{8}{c}{\textit{\textbf{DualEdit Dataset}}} \\
\midrule

InterGen~\cite{liang2024intergen} &
0.3966$\pm$0.0033 &
6.52$\pm$0.20 & 10.63$\pm$0.24 & 13.79$\pm$0.36 &
17.03$\pm$0.36 & 22.47$\pm$0.33 & 25.83$\pm$0.31 \\

TIMotion~\cite{wang2025TIMotion} &
0.2272$\pm$0.0017 &
22.17$\pm$0.39 & 34.22$\pm$0.34 & 41.32$\pm$0.51 &
30.22$\pm$0.32 & 41.69$\pm$0.31 & 48.08$\pm$0.32 \\

InterEdit~\cite{yang2026interedit} &
0.1640$\pm$0.0023 &
26.07$\pm$0.38 & 39.72$\pm$0.20 & 46.66$\pm$0.32 &
41.14$\pm$0.37 & 52.90$\pm$0.43 & 58.66$\pm$0.37 \\

\rowcolor{oursbg}
\textbf{Ours} &
\textbf{0.1476$\pm$0.0026} &
\textbf{48.78$\pm$0.49} & \textbf{63.21$\pm$0.46} & \textbf{68.37$\pm$0.37} &
\textbf{45.03$\pm$0.50} & \textbf{61.89$\pm$0.41} & \textbf{68.57$\pm$0.34} \\

\midrule

\multicolumn{8}{c}{\textit{\textbf{InterEdit3D Dataset}}} \\
\midrule

InterGen~\cite{liang2024intergen} &
0.6338$\pm$0.0053 &
6.23$\pm$0.42 & 9.89$\pm$0.63 & 12.56$\pm$0.72 &
22.84$\pm$0.72 & 31.74$\pm$1.10 & 38.01$\pm$1.03 \\

TIMotion~\cite{wang2025TIMotion} &
0.4647$\pm$0.0056 &
7.08$\pm$0.21 & 11.63$\pm$0.49 & 14.34$\pm$0.40 &
25.74$\pm$0.55 & 35.68$\pm$0.45 & 41.27$\pm$0.45 \\

InterEdit~\cite{yang2026interedit} &
0.4532$\pm$0.0028 &
8.26$\pm$0.27 & 12.46$\pm$0.31 & 15.28$\pm$0.33 &
28.39$\pm$0.45 & 39.31$\pm$0.50 & 46.39$\pm$0.54 \\

\rowcolor{oursbg}
\textbf{Ours} &
\textbf{0.4376$\pm$0.0031} &
\textbf{19.74$\pm$0.41} & \textbf{27.53$\pm$0.46} & \textbf{32.51$\pm$0.46} &
\textbf{31.36$\pm$0.51} & \textbf{43.06$\pm$0.45} & \textbf{50.38$\pm$0.34} \\

\bottomrule
\end{tabular}
\caption{Quantitative comparison on the proposed DualEdit dataset and the InterEdit3D dataset. 
We report mean performance with $95\%$ confidence intervals. R@K values are shown in percentages.}
\label{tab:quantitative_comparison}
\end{table*}

\section{Experiments}
\subsection{Experimental Setup}
\noindent\textbf{Implementation Details:}
DynaPreserve is built on the InterEdit diffusion backbone~\cite{yang2026interedit}, with text features extracted by a frozen CLIP ViT-L/14~\cite{radford2021clip}. We use $1{,}000$ diffusion steps with a cosine schedule and $50$-step DDIM sampling~\cite{song2022ddim}, setting both text and preservation guidance scales to $3.5$. For constrained DTW, the temporal-band ratio, minimum width, and alignment temperature are $0.15$, $15$ frames, and $\tau_{\mathrm{a}}=0.07$; distance thresholds use the $0.20$ and $0.65$ empirical quantiles. Loss weights are $(\lambda_{\alpha},\lambda_u,\lambda_{\mathrm{sm}},\lambda_{\mathrm{pres}},\lambda_{\mathrm{edit}})=(0.05,0.05,0.01,0.005,0.20)$. Starting from checkpoints trained for $1{,}300$ epochs without preservation, we fine-tune the full model for $100$ epochs on DualEdit and $300$ on InterEdit3D using AdamW~\cite{loshchilov2019decoupledweightdecayregularization}, a learning rate of $1\times10^{-5}$, and batch size $32$. The final predicted-field sampling probability is $0.3$.

\noindent\textbf{Benchmarks and Baselines:}
We evaluate DynaPreserve on both InterEdit3D~\cite{yang2026interedit} and DualEdit, training and testing a separate model for each benchmark. We compare against the adapted multi-human motion generation methods InterGen~\cite{liang2024intergen} and TIMotion~\cite{wang2025TIMotion}, together with the text-guided motion editing baseline InterEdit~\cite{yang2026interedit}. Following InterEdit, the generation baselines are extended with source-motion conditioning to support editing. For a fair comparison, all methods use the same motion representation, dataset splits, and evaluation protocol.

\noindent\textbf{Evaluation Metrics:}
Following prior motion-editing evaluation protocols~\cite{athanasiou2024motionfix,yang2026interedit}, we evaluate generated motions in a contrastively trained two-person motion embedding space~\cite{liang2024intergen}. We report generated-to-target retrieval (g2t) and generated-to-source retrieval (g2s) using Recall@K for $K\in\{1,2,3\}$. g2t measures target alignment, while g2s reflects source preservation. Since high g2s may also result from excessive source copying, improved source preservation is meaningful only when target alignment remains strong. We additionally report Fréchet Inception Distance (FID) between generated and real target motions to assess distributional motion quality. A strong editor should achieve high g2t and g2s with low FID. All results are averaged over 10 independent sampling runs.

\subsection{Quantitative Analysis}

Table~\ref{tab:quantitative_comparison} shows that DynaPreserve achieves the best overall performance on both benchmarks. On DualEdit, it improves g2s R@1 from $26.07$ to $48.78$ ($+87.1\%$ relative), while also increasing g2t R@3 from $58.66$ to $68.57$ and reducing FID from $0.1640$ to $0.1476$. On InterEdit3D, it more than doubles all g2s scores and simultaneously improves target alignment and motion quality. These joint gains indicate selective preservation rather than source over-copying. Specifically, the predicted temporal field aligns reusable source content with the output timeline, while the preservation-strength field restricts reuse to instruction-irrelevant units. Noisy-space soft overwrite injects the warped source at a compatible diffusion noise level, and text-conditioned preserve guidance adds preservation as a residual under the same instruction condition. Together, these components reduce unnecessary regeneration in preserved regions while leaving instruction-relevant content free to change.
To directly evaluate the predicted preservation plan, we assess its two fields on the DualEdit test set. The predictor achieves an AUPRC of $0.721$ for preservation-positive positions ($\alpha^{\mathrm{gt}}_{j,p}\geq0.5$), compared with $0.401$ for random ranking, and an NMAE of $0.059$ for temporal alignment.
Human evaluation further supports these results. On DualEdit, DynaPreserve is preferred over InterEdit in $79.0\%$ versus $7.0\%$ of judgments for source preservation and in $70.0\%$ versus $16.0\%$ for instruction following. The complete protocol and results on both benchmarks are provided in the supplementary material.

\subsection{Ablation Studies}
All ablation experiments in the main paper are conducted on the InterEdit3D dataset. 
Table~\ref{tab:main_ablation} analyzes the effect of the proposed preservation-aware components.  
We ablate the predicted temporal alignment $\mathbf{u}$ and preservation strength $\boldsymbol{\alpha}$. 
Replacing the learned temporal alignment with a linear source-to-output time mapping substantially degrades both target alignment and motion quality, showing that the learned temporal correspondence is important for preserving source motion under different timing. 
Setting a uniform $\boldsymbol{\alpha}=\mathbf{1}$ for all valid frames and units yields high g2s but significantly harms g2t and FID, indicating that indiscriminately preserving all regions causes excessive source copying.
Combining uniform $\boldsymbol{\alpha}$ with linear $\mathbf{u}$ performs worst, confirming that both the learned preservation strength and the learned temporal alignment are necessary for effective preservation-aware editing.
Replacing noisy-space soft overwrite with a warped-source value embedding leads to a large drop in source preservation and also slightly weakens target alignment. This indicates that soft overwrite more effectively preserves local source content without preventing instruction-relevant editing.
Table~\ref{tab:cfg_ablation} further studies the preservation-guidance scale. 
Increasing $s_{\mathrm{pres}}$ from $1.0$ to $4.5$ raises g2s, but overly strong guidance gradually reduces g2t and increases FID. We therefore select $s_{\mathrm{pres}}=3.5$ as the default setting, providing a favorable balance between source preservation, target alignment, and motion quality.

\begin{table}[t]
\centering
\small
\setlength{\tabcolsep}{2pt}
\renewcommand{\arraystretch}{1.10}
\begin{tabular}{@{}l c ccc ccc@{}}
\toprule
& & \multicolumn{3}{c}{g2s (\%) $\uparrow$}
& \multicolumn{3}{c}{g2t (\%) $\uparrow$} \\
\cmidrule(lr){3-5} \cmidrule(lr){6-8}
Method & FID $\downarrow$
& R@1 & R@2 & R@3
& R@1 & R@2 & R@3 \\
\midrule

Linear $\mathbf{u}$ &
0.6119 & 11.46 & 18.77 & 22.44 &
28.01 & 38.37 & 45.04 \\

Uniform $\boldsymbol{\alpha}$ &
0.5957 & 54.24 & 66.86 & 72.44 &
22.88 & 33.05 & 39.47 \\

Lin. $\mathbf{u}$ + Unif. $\boldsymbol{\alpha}$ &
1.2673 & 23.11 & 35.55 & 41.14 &
19.77 & 26.76 & 31.91 \\

Replace SO &
0.4444 & 12.27 & 17.31 & 20.93 &
31.07 & 42.43 & 49.53 \\

\rowcolor{oursbg}
\textbf{Ours} &
\textbf{0.4376} &
\textbf{19.74} & \textbf{27.53} & \textbf{32.51} &
\textbf{31.36} & \textbf{43.06} & \textbf{50.38} \\

\bottomrule
\end{tabular}
\caption{Ablation study on InterEdit3D.
SO denotes soft overwrite. We report mean results.}
\label{tab:main_ablation}
\end{table}

\begin{table}[t]
\centering
\small
\setlength{\tabcolsep}{5pt}
\renewcommand{\arraystretch}{1.10}
\begin{tabular}{@{}c c ccc ccc@{}}
\toprule
& & \multicolumn{3}{c}{g2s (\%) $\uparrow$}
& \multicolumn{3}{c}{g2t (\%) $\uparrow$} \\
\cmidrule(lr){3-5} \cmidrule(lr){6-8}
$s_{\mathrm{pres}}$ & FID $\downarrow$
& R@1 & R@2 & R@3
& R@1 & R@2 & R@3 \\
\midrule

1.0 &
0.4284 & 12.22 & 18.71 & 22.54 &
31.65 & 42.67 & 49.36 \\

2.5 &
0.4290 & 16.69 & 23.79 & 28.62 &
31.46 & 43.35 & 50.53 \\

\rowcolor{oursbg}
3.5 &
0.4376 & 19.74 & 27.53 & 32.51 &
31.36 & 43.06 & 50.38 \\

4.0 &
0.4396 & 21.42 & 29.03 & 33.62 &
31.21 & 42.63 & 50.04 \\

4.5 &
0.4430 & 22.69 & 30.44 & 34.98 &
30.76 & 42.31 & 50.00 \\

\bottomrule
\end{tabular}
\caption{Ablation of the preservation-guidance scale
$s_{\mathrm{pres}}$ on InterEdit3D.
We report mean results.}
\label{tab:cfg_ablation}
\end{table}

\begin{figure}[!t]
    \centering
    \includegraphics[width=\linewidth]
    {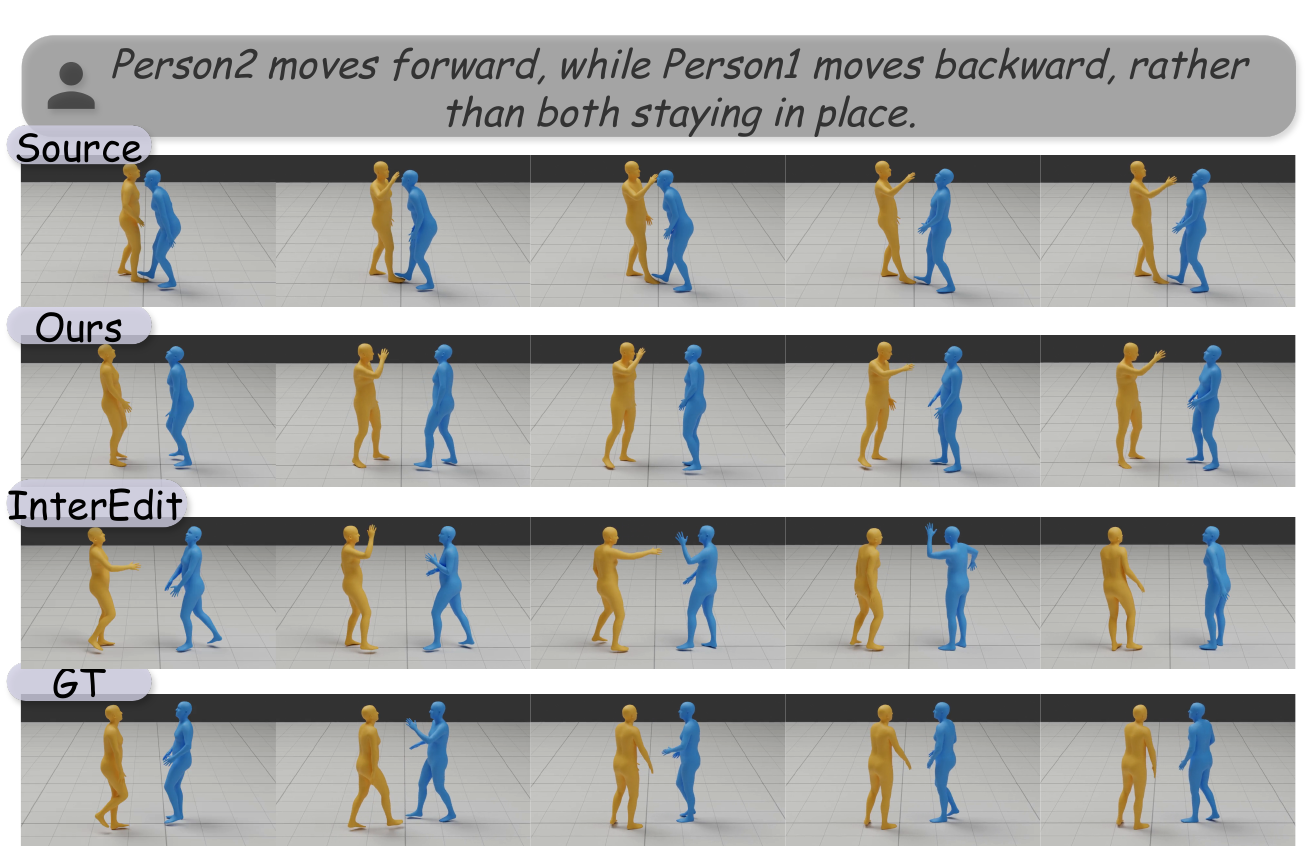}
    \caption{Qualitative results of DynaPreserve and InterEdit.}
    \label{fig:qualitative_results}
\end{figure}

\subsection{Qualitative Results}
Fig.~\ref{fig:qualitative_results} compares DynaPreserve
and InterEdit on a forward--backward motion edit.
DynaPreserve follows the instruction while preserving
Person1's hand gesture and Person2's raised right arm.
In contrast, InterEdit alters the upper-body poses and
arm configurations. This example illustrates how
DynaPreserve balances \emph{instruction following}
and \emph{source preservation} across trajectories, body-part motions, and interaction details.

\section{Conclusion}
We presented \textbf{DynaPreserve}, a DTW-guided framework
that learns what to preserve, how strongly, and from which
source time. This enables temporally aligned source warping
and preservation-guided diffusion without target motion at
inference. We also introduced \textbf{DualEdit}, a benchmark
with fine-grained edits and strong dyadic correspondence.
Results on DualEdit and InterEdit3D demonstrate improved
source preservation, target alignment, and motion quality.

\section*{Acknowledgments}
This work was partially performed on the HoreKa and HoreKa 2 supercomputers at NHR@KIT, supported by the Federal Ministry of Research, Technology and Space and the participating state governments through the NHR funding program.
This work was supported in part by the National Natural Science Foundation of China (Grant No. 62473139 and No. 62388101) and in part by the Hunan Provincial Research and Development Project (Grant No. 2025QK3019).

\bibliography{aaai2027}

\appendix
\section*{Appendix}
\section{Societal Impact and Limitations}
\label{sec:impact_limitations}

\paragraph{Societal impacts.}
DynaPreserve provides a more controllable approach to text-guided multi-human motion editing by allowing users to modify instruction-relevant motion components while retaining trajectories, body-part movements, and interaction details that should remain unchanged. Such a capability could reduce the amount of manual work required to edit multi-person motion sequences and support more efficient content creation in areas such as animation, video games, virtual reality, digital storytelling, and embodied virtual agents. In particular, the ability to express an intended change through natural language may make motion-editing tools more accessible to users who do not have extensive experience with conventional animation software. The release of the DualEdit dataset and implementation can also support reproducibility and encourage further research on fine-grained and preservation-aware motion generation.

At the same time, realistic human-motion editing has potential for misuse. Edited motion sequences could be presented as authentic behavior or incorporated into misleading synthetic media without appropriate disclosure. We therefore encourage users to clearly identify generated or edited content, particularly when it is used in journalism, legal evidence, education, or other sensitive settings. Furthermore, the motion data used for training may not represent the full diversity of human bodies, physical abilities, cultural gestures, or interaction styles. Since the current work does not provide a detailed demographic or fairness analysis, the model may perform unevenly for motion patterns that are underrepresented in the training data. Applications involving recorded human motion should also respect the consent, privacy, and licensing rights of the individuals from whom the motion data are obtained. Human review remains important when the generated motions are used in safety-critical simulations or applications involving physical human--robot interaction.

\paragraph{Limitations.}
DynaPreserve may struggle with complex physical contacts, long-horizon interactions, highly specific instructions, and edits for which DTW cannot establish reliable source--target correspondences. Its predefined motion units and indirect treatment of interaction features may overlook fine-grained joint dependencies and tightly coupled contacts. Although unit-level preservation planning is conceptually extensible to more participants, our current implementation and evaluation are limited to two-person interactions due to dataset availability. Future work should explore stronger physical priors, collision-aware constraints, multi-party coordination, object interactions, and broader human evaluation.

\section{Motion Representation and Preservation-Unit Mapping}
\label{sec:motion_representation}

\paragraph{Motion representation.}
Following InterEdit~\cite{yang2026interedit}, we represent each participant using a 262-dimensional motion vector. For participant $h\in\{a,b\}$ at frame $t$, the representation is
\begin{equation}
\mathbf{x}^{h}_{t}
=
\left[
\mathbf{p}^{h}_{t};
\mathbf{v}^{h}_{t};
\mathbf{r}^{h}_{t};
\mathbf{c}^{h}_{t}
\right]
\in\mathbb{R}^{262},
\end{equation}
where
$\mathbf{p}^{h}_{t}\in\mathbb{R}^{22\times3}$ contains the global positions of 22 joints,
$\mathbf{v}^{h}_{t}\in\mathbb{R}^{22\times3}$ contains their velocities,
$\mathbf{r}^{h}_{t}\in\mathbb{R}^{21\times6}$ contains the 6D rotations of the non-root joints, and
$\mathbf{c}^{h}_{t}\in\mathbb{R}^{4}$ contains binary foot-contact states. The two participants are concatenated to form
\[
\mathbf{X}_{t}
=
[\mathbf{x}^{a}_{t};\mathbf{x}^{b}_{t}]
\in\mathbb{R}^{524}.
\]
The per-person channel layout is therefore $[0,66)$ for positions, $[66,132)$ for velocities, $[132,258)$ for rotations, and $[258,262)$ for foot contacts.

\paragraph{Preservation-unit descriptors.}
We construct 14 preservation units: one trajectory unit and five body-part units for each participant, together with root-level and hand-level interaction units. For each trajectory unit, the DTW descriptor contains the horizontal root displacement relative to the first frame, frame-to-frame horizontal root velocity, and horizontal body-facing direction estimated from the hip axis. For each body-part unit, it contains the corresponding 6D joint rotations, root-relative joint positions, and frame-to-frame root-relative joint displacements; the leg units additionally contain their foot-contact states.
The root-interaction descriptor contains the relative horizontal root displacement, inter-person root distance, and facing-direction similarity. The hand-interaction descriptor contains the four pairwise distances between the left and right hands of the two participants. Source and target descriptors are jointly standardized for each sample and unit before computing the DTW cost.

\paragraph{Mapping to motion channels.}
The DTW descriptors used to estimate temporal correspondence need not coincide exactly with the channels to which preservation is applied. Table~\ref{tab:unit_feature_mapping} summarizes the mapping used to construct the warped source and channel-wise preservation field. The same mapping is applied symmetrically to both participants.

\begin{table}[t]
\centering
\small
\setlength{\tabcolsep}{4pt}
\renewcommand{\arraystretch}{1.10}
\resizebox{\columnwidth}{!}{%
\begin{tabular}{@{}l l l@{}}
\toprule
Unit
& Joint set / relation
& Applied channels (weight $\lambda$) \\
\midrule

Trajectory
& Root
& Horizontal root position and velocity ($1.00$) \\
\addlinespace[3pt]

Torso
& $\{0,3,6,9,12,15\}$
& \begin{tabular}[t]{@{}l@{}}
  6D rotations ($1.00$)\\
  Joint velocities ($0.25$)
  \end{tabular} \\
\addlinespace[3pt]

Left arm
& $\{13,16,18,20\}$
& \begin{tabular}[t]{@{}l@{}}
  6D rotations ($1.00$)\\
  Joint velocities ($0.30$)
  \end{tabular} \\
\addlinespace[3pt]

Right arm
& $\{14,17,19,21\}$
& \begin{tabular}[t]{@{}l@{}}
  6D rotations ($1.00$)\\
  Joint velocities ($0.30$)
  \end{tabular} \\
\addlinespace[3pt]

Left leg
& $\{1,4,7,10\}$
& \begin{tabular}[t]{@{}l@{}}
  6D rotations ($1.00$)\\
  Joint velocities ($0.40$)\\
  Foot contacts ($0.70$)
  \end{tabular} \\
\addlinespace[3pt]

Right leg
& $\{2,5,8,11\}$
& \begin{tabular}[t]{@{}l@{}}
  6D rotations ($1.00$)\\
  Joint velocities ($0.40$)\\
  Foot contacts ($0.70$)
  \end{tabular} \\
\addlinespace[3pt]

Root interaction
& Relative roots and facing
& Predictor supervision only \\

Hand interaction
& Pairwise hand distances
& Predictor supervision only \\

\bottomrule
\end{tabular}%
}
\caption{
Mapping from preservation units to the motion channels used for source warping and feature-level preservation. Values in parentheses denote the application weights $\lambda$. Joint 0 denotes the root, whose rotation is not included in the representation. Interaction units supervise preservation-plan prediction but are not directly mapped to overwrite channels.
}
\label{tab:unit_feature_mapping}
\end{table}

For each trajectory or body-part unit, its temporal coordinate is used to linearly sample the associated source channels, and its preservation strength is multiplied by the corresponding weight in Table~\ref{tab:unit_feature_mapping}. When multiple units affect the same channel, we retain the maximum weighted preservation strength. Body-part position channels contribute to DTW correspondence estimation but are not directly overwritten; feature-level preservation is applied to trajectory, rotation, velocity, and leg-contact channels.
The two interaction units do not have independent channels in the motion representation. Instead, they are relational quantities jointly induced by both participants. We therefore use them to supervise the shared preservation-plan predictor while realizing the final feature-level preservation through the associated trajectory and body-part channels.

\section{Details of DualEdit-New Construction}
\label{sec:dataset_construction}

This section provides additional details on the retrieval, annotation, and quality-control pipeline used to construct DualEdit-New. Starting from complete two-person motions in the InterHuman motion corpus~\cite{liang2024intergen}, we retrieve interaction-level source--target candidates and progressively curate them through edit-instruction annotation, confidence grading, and manual cross-checking.

\paragraph{Dyadic motion retrieval.}
We use a pretrained InterCLIP model~\cite{liang2024intergen}, which is contrastively trained to align textual descriptions and two-person motions in a shared representation space. All complete two-person motion sequences in InterHuman are encoded using the frozen InterCLIP motion encoder. For each motion, we compute its cosine similarity to the other motions in the corpus and retrieve its first- and second-nearest neighbors as potential editing targets. This procedure produces an initial pool of $14,392$ source--target candidate pairs.

\paragraph{Edit-instruction annotation and confidence grading.}
The candidate pairs are distributed among $8$ annotators. For each pair, the annotator observes the source and target motions and writes an instruction describing the changes required to transform the source motion into the target motion. The instruction is expected to capture the meaningful differences between the two motions while avoiding unsupported descriptions or unnecessary restatement of unchanged content.
Each candidate is additionally assigned one of three quality levels:
\begin{itemize}
    \item \textbf{Level 0: invalid or unannotatable.}
    The motion pair does not support a reliable editing instruction, for example because the motions are nearly identical, severely mismatched, ambiguous, unrelated, or excessively complex.

    \item \textbf{Level 1: annotatable but uncertain.}
    A plausible editing instruction can be written, but the source--target correspondence or instruction contains subtle, incomplete, or potentially ambiguous details.

    \item \textbf{Level 2: high confidence.}
    The annotator considers the source--target correspondence meaningful and the instruction accurate and unambiguous.
\end{itemize}

Among the $14,392$ annotated candidates, $1,607$ are assigned Level~0, $5,136$ are assigned Level~1, and $7,649$ are assigned Level~2. All Level~0 candidates are discarded immediately, leaving $12,785$ Level~1 and Level~2 annotations for further quality control.

\paragraph{Cross-checking and quality control.}
All Level~1 and Level~2 annotations are subsequently cross-checked by annotators other than the original annotator. 
During cross-checking, the annotators jointly consider the validity of the source--target pair and the quality of its editing instruction. Specifically, they verify whether:
\begin{itemize}
    \item the source and target motions exhibit a meaningful and describable editing relation;
    \item the instruction accurately covers the relevant differences between the two motions;
    \item the instruction does not contain ambiguous, incorrect, or unsupported descriptions;
    \item the instruction avoids describing content that is already shared by the source and target motions; and
    \item the sample is not invalid, excessively complex, or duplicated.
\end{itemize}

Level~1 samples are retained only when cross-checking confirms that the editing relation and instruction are sufficiently clear and reliable. Level~2 samples are also cross-checked rather than being accepted solely based on the confidence of the original annotator.

Samples receiving highly inconsistent judgments during cross-checking are regarded as having high inter-annotator disagreement and are discarded. We remove such samples rather than retaining potentially ambiguous supervision. Consequently, every sample included in DualEdit-New has passed both primary annotation and subsequent cross-checking.

Following this quality-control procedure, $2,375$ of the $12,785$ Level~1 and Level~2 candidates are removed, and $10,410$ high-quality source--target--instruction triplets are retained as DualEdit-New. This corresponds to an overall retention rate of $72.3\%$ relative to the initial candidate pool.

\section{Human Evaluation}
\label{sec:human_evaluation}

\paragraph{Evaluation protocol.}
We conduct a blind human evaluation comparing DynaPreserve with InterEdit. We select 20 test cases, including 10 from DualEdit and 10 from InterEdit3D. The cases cover diverse body-part, trajectory, timing, spatial-relation, and action edits.

For each case, participants are shown the source motion, editing instruction, and two anonymized outputs edited by DynaPreserve and InterEdit. Both outputs use identical viewpoints, playback speeds, and rendering settings. The target motion is not shown, preventing participants from simply selecting the output closest to a particular reference.

\paragraph{Evaluation criteria.}
Participants compare the outputs according to three criteria:
\begin{enumerate}
    \item \textbf{Instruction Following:} Which output better performs the edit described by the instruction?
    \item \textbf{Source Preservation:}
    Which output better preserves unaffected source content?
    \item \textbf{Motion Quality:}
    Which output is more natural, smooth, and physically plausible?
\end{enumerate}
For each criterion, participants select the first output, the second output, or \emph{Tie}.

\paragraph{Participants and aggregation.}
Ten participants evaluate all 20 cases, yielding 100 judgments per dataset and criterion. We report win, tie, and loss rates for DynaPreserve.

\begin{table}[t]
\centering
\small
\setlength{\tabcolsep}{4pt}
\renewcommand{\arraystretch}{1.08}
\resizebox{\columnwidth}{!}{%
\begin{tabular}{@{}llccc@{}}
\toprule
Dataset & Criterion
& Win (\%) & Tie (\%) & Lose (\%) \\
\midrule
DualEdit
& Instruction Following & 70.0 & 14.0 & 16.0 \\
& Source Preservation   & 79.0 & 14.0 &  7.0 \\
& Motion Quality        & 66.0 & 16.0 & 18.0 \\
\midrule
InterEdit3D
& Instruction Following & 60.0 & 18.0 & 22.0 \\
& Source Preservation   & 73.0 & 16.0 & 11.0 \\
& Motion Quality        & 57.0 & 19.0 & 24.0 \\
\bottomrule
\end{tabular}%
}
\caption{
Blind pairwise human evaluation of DynaPreserve against InterEdit.
}
\label{tab:human_evaluation}
\end{table}

As shown in Table~\ref{tab:human_evaluation}, DynaPreserve receives higher win than loss rates for all criteria on both datasets. The strongest preference is observed for source preservation, with win rates of $79.0\%$ on DualEdit and $73.0\%$ on InterEdit3D, compared with loss rates of only $7.0\%$ and $11.0\%$, respectively. DynaPreserve is also preferred for instruction following and motion quality, indicating that improved preservation does not result from indiscriminate source copying.

\paragraph{Human Evaluation of DTW-Derived Preservation Plans.}

To assess the reliability of DTW-derived preservation supervision beyond motion-similarity metrics, we conduct an additional unit-level human evaluation on 50 source--target motion pairs across 14 preservation units, yielding 2,100 ratings on a five-point scale. The preservation plans receive an average rating of $4.40$ out of $5$, with $88.95\%$ of ratings being at least $4$. Moreover, $82.00\%$ of evaluated unit-level cases receive ratings of at least $4$ from all raters. These results provide human evidence supporting the reliability of DTW-derived preservation supervision.

\section{Additional Ablation Studies}
\label{sec:additional_ablation}
\paragraph{Predicted-field sampling probability.}
We study the final probability $p_{\mathrm{pred}}$ of using predicted preservation fields during training. All settings follow the same GT-to-prediction transition schedule and differ only in the final sampling probability.
\begin{table}[t]
\centering
\small
\setlength{\tabcolsep}{4pt}
\renewcommand{\arraystretch}{1.08}
\resizebox{\columnwidth}{!}{%
\begin{tabular}{@{}c c ccc ccc@{}}
\toprule
& FID $\downarrow$
& \multicolumn{3}{c}{g2s Retrieval (\%) $\uparrow$}
& \multicolumn{3}{c}{g2t Retrieval (\%) $\uparrow$} \\
\cmidrule(lr){3-5}
\cmidrule(lr){6-8}
$p_{\mathrm{pred}}$
&
& R@1 & R@2 & R@3
& R@1 & R@2 & R@3 \\
\midrule

$0.0$
& 0.1355$\pm$0.0011
& 50.36$\pm$0.25
& 63.20$\pm$0.23
& 68.51$\pm$0.32
& 44.54$\pm$0.60
& 59.19$\pm$0.38
& 65.63$\pm$0.28 \\

\rowcolor{oursbg}
$0.3$
& 0.1476$\pm$0.0026
& 48.78$\pm$0.49
& 63.21$\pm$0.46
& 68.37$\pm$0.37
& 45.03$\pm$0.50
& 61.89$\pm$0.41
& 68.57$\pm$0.34 \\

$0.5$
& 0.1535$\pm$0.0027
& 47.27$\pm$0.49
& 62.05$\pm$0.49
& 67.26$\pm$0.33
& 45.07$\pm$0.30
& 61.45$\pm$0.40
& 68.15$\pm$0.31 \\

$1.0$
& 0.1648$\pm$0.0008
& 44.26$\pm$0.33
& 58.98$\pm$0.29
& 64.51$\pm$0.30
& 44.57$\pm$0.42
& 60.64$\pm$0.33
& 67.05$\pm$0.42 \\

\bottomrule
\end{tabular}%
}
\caption{
Effect of the final predicted-field sampling probability $p_{\mathrm{pred}}$ on DualEdit. Here, $p_{\mathrm{pred}}=0$ denotes GT-only conditioning, while $p_{\mathrm{pred}}=1$ uses predicted fields throughout the final training stage. A moderate probability of $0.3$ provides the best overall balance between source preservation, target alignment, and motion quality.
}
\label{tab:pred_sampling_ratio}
\end{table}
Introducing predicted fields during training substantially improves target alignment relative to GT-only conditioning, demonstrating the benefit of reducing the training--inference discrepancy. However, using predicted fields too frequently weakens source preservation and increases FID. The setting $p_{\mathrm{pred}}=0.3$ achieves the best g2t R@2--3 and nearly the best g2s R@2--3, while retaining substantially better FID and source preservation than $p_{\mathrm{pred}}=1.0$. We therefore adopt $p_{\mathrm{pred}}=0.3$ in the main experiments.

\paragraph{Preservation Plan Ablation and Robustness.}

We further investigate the importance of unit-specific temporal alignment and the robustness of preservation plans. In addition to the linear alignment baseline in Table~\ref{tab:main_ablation}, we consider a shared alignment strategy in which all preservation units use the same temporal alignment field. We also evaluate three perturbations of the preservation plan: adding Gaussian noise with $\sigma=0.1$ to the preservation strength $\boldsymbol{\alpha}$, inverting the preservation strength as $1-\boldsymbol{\alpha}$, and distorting the temporal alignment as $\mathbf{u}^{4}$.
\begin{table}[t]
\centering
\small
\setlength{\tabcolsep}{4pt}
\renewcommand{\arraystretch}{1.10}
\begin{tabular}{@{}lccc@{}}
\toprule
Method
& g2s R@3 $\uparrow$
& g2t R@3 $\uparrow$
& FID $\downarrow$ \\
\midrule
Shared alignment
& 28.27 & 49.66 & 0.4721 \\
Noisy $\boldsymbol{\alpha}$
& 29.66 & 50.07 & 0.4413 \\
Inverted $\boldsymbol{\alpha}$
& 63.91 & 42.94 & 0.5130 \\
Distorted $\mathbf{u}$
& 23.45 & 49.01 & 0.4794 \\
\rowcolor{oursbg}
\textbf{DynaPreserve}
& 32.51 & \textbf{50.38} & \textbf{0.4376} \\
\bottomrule
\end{tabular}
\caption{Additional preservation-plan ablations and
robustness analysis on InterEdit3D.
Retrieval scores are reported in percentages.}
\label{tab:preservation_robustness}
\end{table}
As shown in Table~\ref{tab:preservation_robustness}, unit-specific alignment achieves better source preservation, target alignment, and motion quality than shared alignment. Adding moderate noise to the preservation strength causes a relatively small performance degradation, indicating tolerance to preservation-strength noise. In contrast, inverted preservation substantially increases source retrieval while degrading target alignment and motion quality, suggesting excessive source copying. Distorted temporal alignment also degrades performance, highlighting the importance of accurate temporal correspondence.

\section{Inference Efficiency and Model Size}
\label{sec:efficiency}

\paragraph{Inference protocol.} At inference time, the desired output length $T_x$ is specified by the user. For quantitative evaluation, we provide the ground-truth target length to DynaPreserve and all compared baselines to ensure a consistent evaluation
protocol. No ground-truth target motion is provided during inference.

\paragraph{Computational efficiency.} We compare the inference efficiency and model size of DynaPreserve with InterEdit and the InterGen baseline. All methods are evaluated under the same hardware and inference settings. Inference time is reported as the mean and standard deviation over $50$ repeated runs, and model size is measured by the number of trainable parameters.
As shown in Table~\ref{tab:efficiency},
DynaPreserve achieves comparable inference time
and peak GPU memory consumption to InterEdit, while remaining substantially more efficient than the InterGen baseline. These results indicate that preservation-plan prediction, source warping, and preservation-guided denoising introduce relatively minor computational overhead.
\begin{table}[t]
\centering
\small
\setlength{\tabcolsep}{3pt}
\renewcommand{\arraystretch}{1.10}
\begin{tabular}{@{}lccc@{}}
\toprule
Method
& \shortstack{Inference time\\(s) $\downarrow$}
& \shortstack{Peak memory\\(GiB) $\downarrow$}
& \shortstack{Params.\\(M) $\downarrow$} \\
\midrule
InterEdit
& $0.466\pm0.015$
& 0.873
& 97.652 \\
InterGen
& $1.067\pm0.011$
& 1.447
& 251.223 \\
\rowcolor{oursbg}
\textbf{DynaPreserve}
& $0.489\pm0.018$
& 0.928
& 107.006 \\
\bottomrule
\end{tabular}
\caption{Inference efficiency, peak GPU memory
consumption, and trainable model parameters.}
\label{tab:efficiency}
\end{table}

\section{Additional Results}
\label{sec:additional_results}

\subsection{Direct Geometric Evaluation}

To complement embedding-based retrieval and FID metrics, we evaluate motion editing performance using direct geometric measures. Compared with InterEdit, DynaPreserve reduces target MPJPE by $8.13$ cm and two-person root-offset error by $16.35$ cm. It also reduces unchanged-region source error by $16.0\%$ and changed-region target error by $3.1\%$, where changed and unchanged regions are identified from ground-truth source--target joint differences. These results provide direct geometric evidence of selective editing and source preservation beyond global embedding-based metrics.

\subsection{Stratified Performance Analysis}

\paragraph{Source--target similarity.} We analyze DynaPreserve across low-, medium-, and high-similarity source--target motion pairs on DualEdit using the pretrained InterCLIP motion encoder. The mean preservation strength increases from $0.25$ to $0.29$ and $0.40$, while the proportion of strongly preservable positions ($\alpha\geq0.7$) increases from $18.9\%$ to $23.5\%$ and $34.2\%$. Compared with InterEdit, DynaPreserve improves g2s/g2t R@3 by $21.7/7.7$, $21.8/10.7$, and $19.6/9.6$ percentage points across the three similarity groups, respectively. These results suggest that DynaPreserve adapts preservation to source--target similarity while remaining effective across different similarity levels.

\paragraph{Motion sequence length.}
Across short, medium, and long motion sequences on DualEdit, DynaPreserve improves g2s/g2t R@3 over InterEdit by $15.4/5.6$, $22.3/11.5$, and $25.4/10.9$ percentage points, respectively, while reducing FID by $5.7\%$, $11.4\%$, and $18.2\%$. These results demonstrate consistent improvements across different sequence lengths.

\paragraph{Edit types.}
DynaPreserve also achieves consistent improvements across diverse edit categories on DualEdit. Compared with InterEdit, the improvements in g2s/g2t R@3 and reductions in FID are $21.1/16.0$ percentage points and $13.6\%$ for upper-limb kinematics, $21.7/14.2$ percentage points and $14.7\%$ for local body kinematics, $23.8/16.9$ percentage points and $16.5\%$ for pose/posture, $19.6/10.8$ percentage points and $8.2\%$ for spatial/trajectory edits, and $22.2/9.7$ percentage points and $12.0\%$ for temporal coordination.

\subsection{Additional Quantitative Visualization}

\begin{figure*}[t]
    \centering
    \includegraphics[width=0.47\textwidth]
    {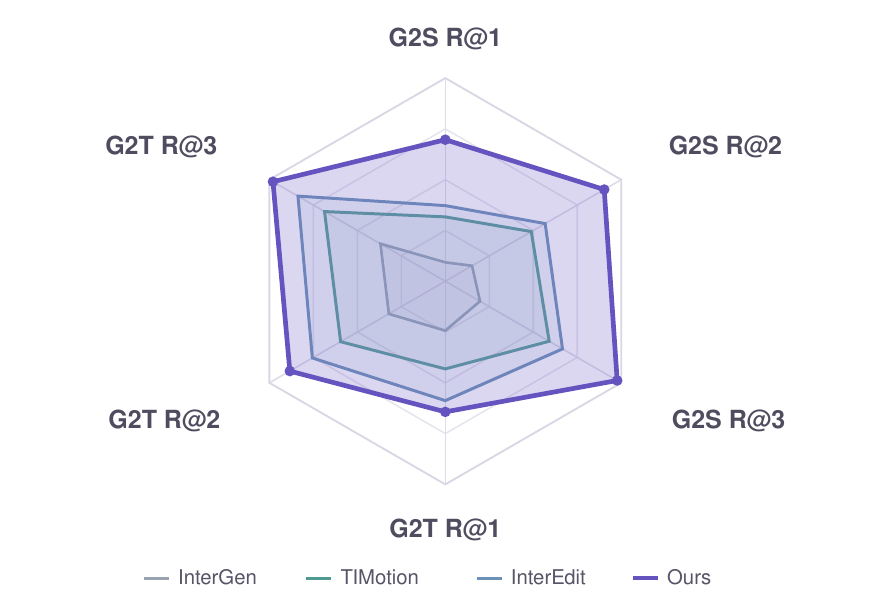}
    \hfill
    \includegraphics[width=0.47\textwidth]
    {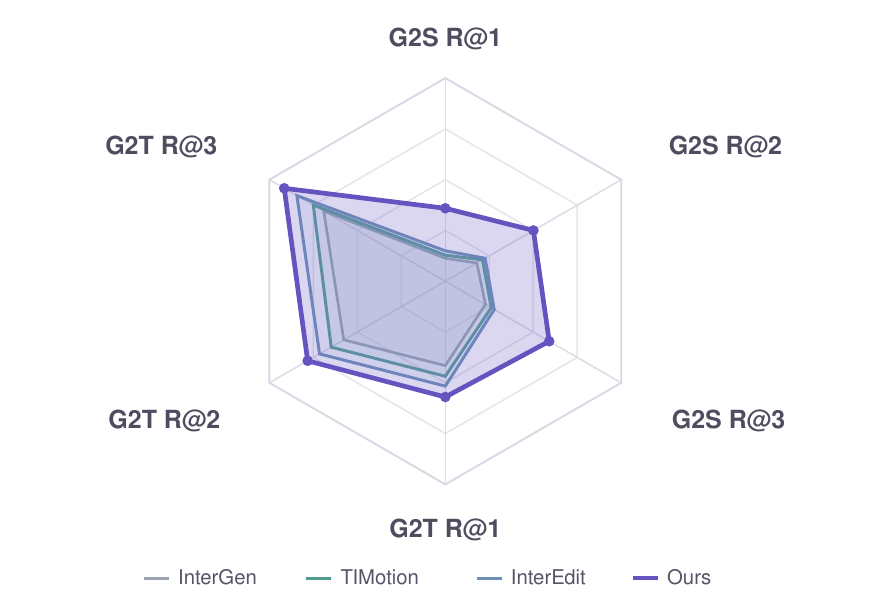}
    \caption{Quantitative comparison of DynaPreserve
    and competing methods on DualEdit (left) and
    InterEdit3D (right).}
    \label{fig:radar_comparison}
\end{figure*}

We visualize the quantitative results on DualEdit and InterEdit3D from Table~\ref{tab:quantitative_comparison} using radar charts. As illustrated in Fig.~\ref{fig:radar_comparison}, DynaPreserve achieves consistent improvements in generated-to-source and generated-to-target retrieval across both benchmarks.

\subsection{Additional Qualitative Results}

We further present qualitative comparisons between DynaPreserve and InterEdit on out-of-distribution editing instructions.
\begin{figure*}[t]
    \centering
    \includegraphics[width=\textwidth]
    {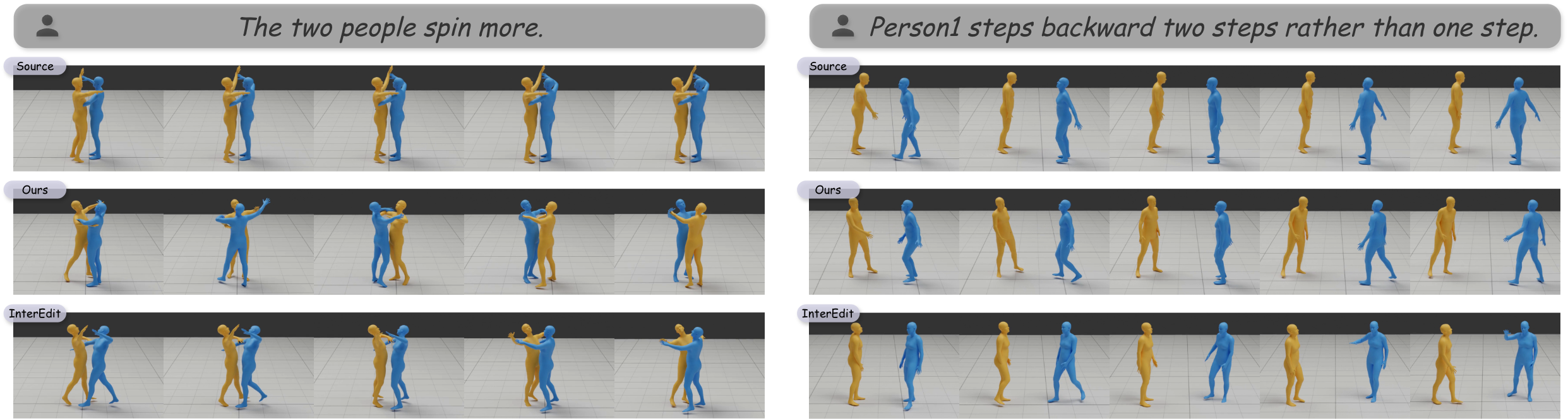}
    \caption{Additional qualitative comparisons
    between DynaPreserve and InterEdit on
    out-of-distribution editing instructions.}
    \label{fig:qualitative_ood}
\end{figure*}
As shown in Fig.~\ref{fig:qualitative_ood}, for the instruction \textit{``The two people spin more,''} DynaPreserve increases rotation while maintaining the original upper-body poses. For the additional backward-step instruction, DynaPreserve preserves Person1's final turn and open-arm pose while keeping Person2 stable. In contrast, InterEdit introduces unintended changes in upper-body motion, arm configurations, or trajectories. These examples further illustrate the ability of DynaPreserve to balance instruction following and source preservation.

\section{Discussion}

\paragraph{Role of interaction-unit supervision.} Root- and hand-level interaction units describe relational quantities jointly induced by both participants rather than independent motion channels. Their supervision shapes the shared representations of the preservation-plan predictor, thereby contributing to trajectory- and body-part-level preservation predictions. Directly applying overwrite constraints to relational features could introduce redundant or conflicting constraints.

\paragraph{Text-conditioned preserve guidance.} Our three-branch guidance formulation allows independent control of text-guided editing and preservation through $s_c$ and $s_{\mathrm{pres}}$, respectively. By rearranging Eq.~\eqref{eq:preserve_cfg}, we obtain
\begin{equation}
\begin{aligned}
\widehat{\mathbf{X}}_0
={}& (1-s_c)\widehat{\mathbf{X}}_0^{s} \\
&+(s_c-s_{\mathrm{pres}})
\widehat{\mathbf{X}}_0^{c} \\
&+s_{\mathrm{pres}}
\widehat{\mathbf{X}}_0^{c,p}.
\end{aligned}
\end{equation}

When $s_c=s_{\mathrm{pres}}=s$, the formulation
reduces to
\begin{equation}
\widehat{\mathbf{X}}_0
=
(1-s)\widehat{\mathbf{X}}_0^{s}
+s\widehat{\mathbf{X}}_0^{c,p}.
\end{equation}

This is a special case of the general three-branch formulation. As shown in Table~\ref{tab:cfg_ablation}, setting $s_{\mathrm{pres}}=2.5$ while retaining $s_c=3.5$ further improves target retrieval and FID compared with the default setting, at the cost of lower source retrieval. The formulation thus provides flexibility in balancing instruction following and source preservation.

\end{document}